\documentclass[10pt,twocolumn,letterpaper]{article}
\usepackage[OT1]{fontenc}
\usepackage{cvpr}
\usepackage{times,graphicx,amsmath,amssymb,booktabs,tabularx}
\usepackage[numbers,sort&compress]{natbib}
\usepackage[pagebackref,breaklinks,colorlinks,allcolors=blue]{hyperref}
\def\confName{CVPR}\def\confYear{2027}
\usepackage{xspace}
\newcommand{\modelname}{VILM\xspace}
\title{\modelname: Voxel-Indexed Latent Memory for Video World Models}
\author{Changsong Lei$^{1,2}$ \quad Sheng Ye$^{1}$ \quad Mengfei Xia$^{2}$ \quad Yuze He$^{1}$\\[2pt]
Kairui Wen$^{1}$ \quad Shaocong Wang$^{1}$ \quad Yong-Jin Liu$^{1}$\\[5pt]
$^{1}$Tsinghua University \qquad $^{2}$Ant Group}
\makeatletter
\patchcmd{\@maketitle}{24pt}{14pt}{}{}
\apptocmd{\@maketitle}{\vspace{-9pt}\begin{minipage}{\textwidth}
    \centering
    \includegraphics[width=\textwidth]{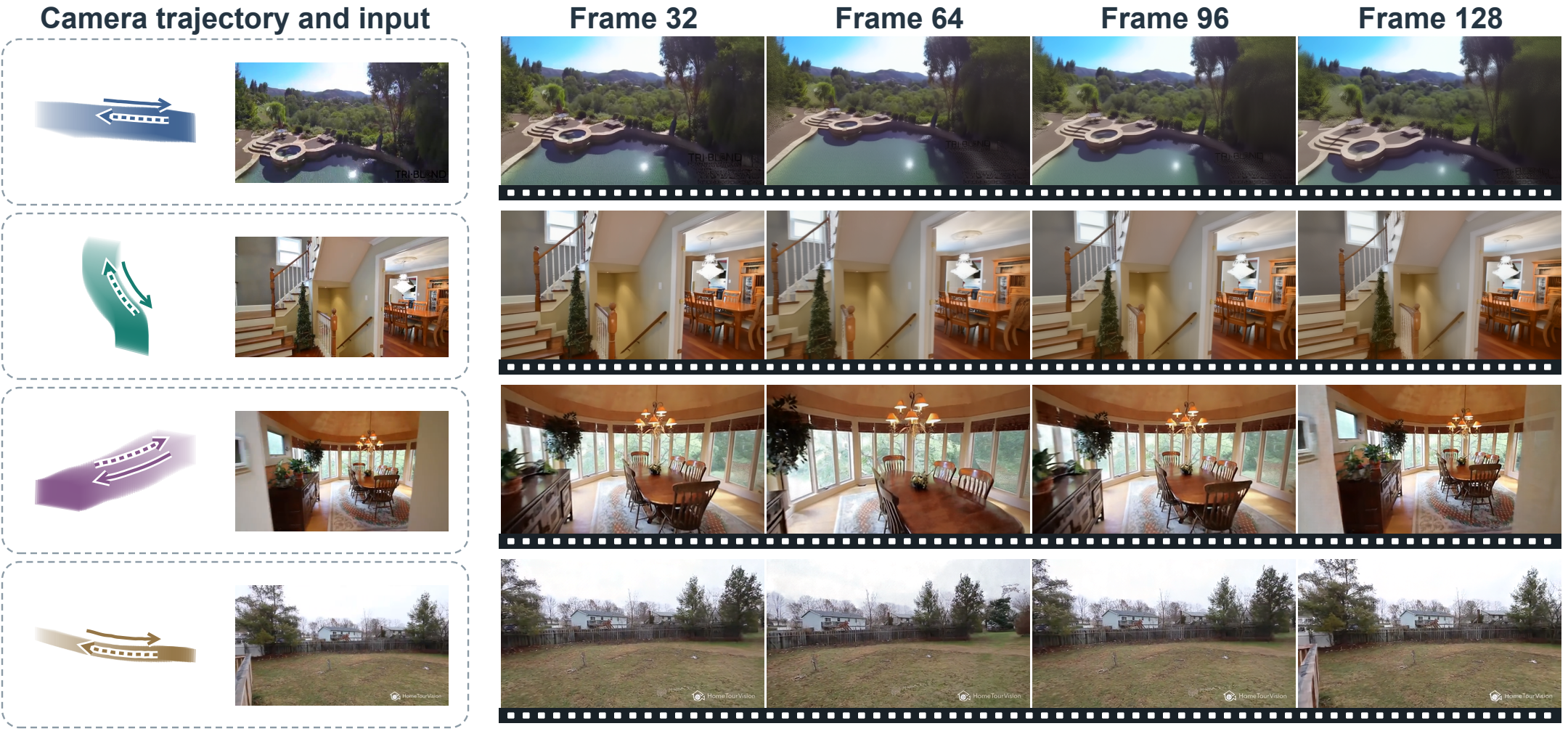}
    \captionsetup{hypcap=false}
    \captionof{figure}{\textbf{Exploring and revisiting scenes with \modelname{}.}
    Starting from a single image, \modelname{} generates novel views along
    a camera trajectory and recalls previously seen content from its
    voxel-indexed latent memory. Multi-view latent readout and retrieved
    keyframes help preserve the overall layout of indoor and outdoor
    scenes as the camera moves away and returns to the input viewpoint.
    In the examples shown, the camera reverses direction at frame 64
    and returns to the input viewpoint at frame 128.}
    \label{fig:teaser}
\end{minipage}\par\medskip}{}{\GenericError{}{Failed to place the first figure}{}{}}
\makeatother
\begin{document}
\setlength{\dbltextfloatsep}{12pt plus 2pt minus 2pt}
\setlength{\textfloatsep}{12pt plus 2pt minus 2pt}
\setlength{\intextsep}{9pt plus 2pt minus 2pt}
\setlength{\bibsep}{2pt plus 1pt minus 1pt}
\maketitle
\begin{abstract}
Video world models use explicit 3D memory to preserve spatial consistency across generated views. However, RGB-space memories store dense scene observations and require rendering and re-encoding to condition generation on a new view. We propose \modelname, a voxel-indexed latent memory framework that stores observations in sparse voxels together with their source viewing geometry. Given a target camera, \modelname identifies visible memory entries and uses target-conditioned attention to aggregate relevant observations into target-aligned latent features for generation. Reading directly from latent memory avoids RGB rendering and VAE re-encoding. Newly generated latent representations are incorporated into memory to support subsequent generation. \modelname compresses stored observations to limit memory growth and reuses visibility information from the same readout to retrieve historical keyframes without a separate rendering pass. The retrieved keyframe latents retain their original spatial layout and complement the target-aligned conditions. 
Experiments on RealEstate10K and DL3DV show that VILM
achieves competitive forward generation quality and
improves viewpoint revisiting over the evaluated baselines,
while reducing computational and memory overhead.

\end{abstract}
\section{Introduction}

Recent advances in camera-conditioned video diffusion models~\cite{he2025cameractrl,zheng2024cami2v,feng2025i2vcontrolcamera,zhou2025stable, He_2025_ICCV, Wang_2025_CVPR, Bahmani_2025_CVPR,Wang_2026_CVPR} have enabled increasingly realistic video generation, creating new possibilities for visual world simulation. Conditioned on an initial image and a camera trajectory, these models can synthesize observations as a viewer explores an environment. Extending generation beyond a single clip can proceed autoregressively, with previously generated content conditioning subsequent predictions. However, without a memory of previously observed regions, these models can struggle to maintain spatial consistency. Scene layouts may gradually change, and objects may appear differently when the camera returns to a previously observed region~\cite{xiao2025worldmem}.

3D scene memory provides a spatial basis for reusing historical observations. Rendering-based approaches~\cite{yu2025viewcrafter,ren2025gen3c,wu2025genfusion,zhu2026gaussfusion} store scene appearance in RGB space using representations such as colored point clouds or 3D Gaussians. In iterative generation, newly generated observations can be used to update the scene representation. Given a target camera, the stored representation is rendered from that viewpoint, and the resulting RGB image is encoded by a VAE to condition subsequent video generation. By organizing historical observations in a shared 3D coordinate system, these methods provide spatially aligned references that help preserve scene structure and appearance across viewpoints.

Despite these benefits, reading from RGB-space memory introduces computational overhead at each autoregressive step. Each memory query requires rendering the target view at pixel resolution and encoding the resulting image with the VAE. Reading directly from latent memory avoids these two operations while retaining the spatial organization of historical observations. Storage can still grow as the memory accumulates overlapping observations of the same surfaces.

Even when two views observe the same surface, its appearance can vary with the viewing angle. Averaging their features at write time can discard details that are useful from particular viewpoints. When several observations cover the same surface, their usefulness depends on the target view. A source view close to the target viewing direction may capture the surface from a more relevant angle, while another view may reveal occluded regions or resolve finer details. This motivates a latent memory that retains complementary observations along with their source viewing conditions, compresses redundant ones, and fuses the retained observations according to the target view.

We propose \modelname{}, a voxel-indexed latent memory framework for
video world models, as illustrated in Fig.~\ref{fig:teaser}.
\modelname{} stores latent features in a sparse voxel index and records
their 3D positions, viewing conditions, and source-frame indices.
To limit memory growth, it compresses redundant features while retaining
complementary features of the same surface from different viewpoints.
Given a target camera, \modelname{} identifies visible surfaces and
gathers their stored features. A target-conditioned attention module
then fuses these features based on their viewing directions to construct spatially aligned conditions for video
generation.

The same visibility query also guides keyframe retrieval.
\modelname{} uses the source-frame indices associated with visible
voxels to select keyframes that cover complementary parts of the target
view. The retrieved latents preserve the appearance and spatial layout
of their source frames. The generator uses both the target-aligned
features and retrieved references to synthesize the next video segment.
\modelname{} then associates the generated latents with estimated
geometry and writes them directly back into memory, avoiding an
additional VAE encoding step.

We evaluate VILM on RealEstate10K~\cite{zhou2018stereo} and DL3DV~\cite{Ling_2024_CVPR} in forward video generation and viewpoint revisiting. 
Experiments show that VILM achieves competitive performance
in forward video generation and stronger results in
viewpoint revisiting.

\begin{figure*}[t]
    \centering
    \includegraphics[width=\textwidth]{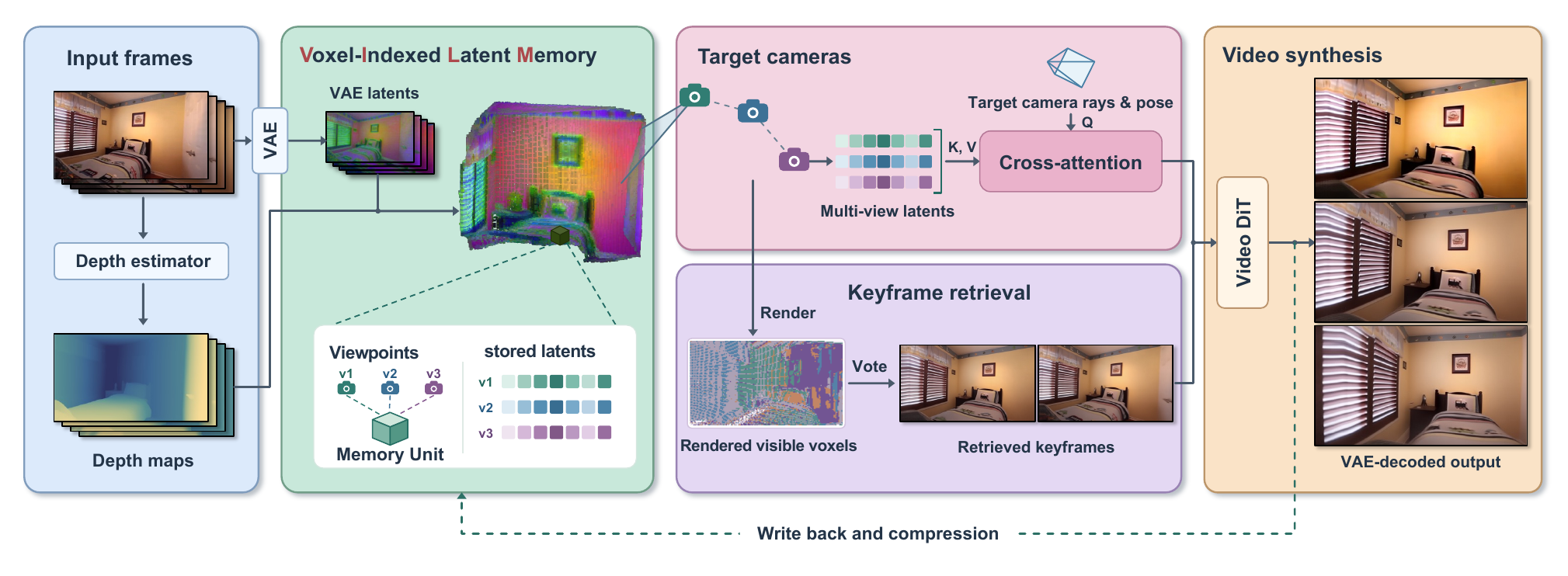}
    \caption{\textbf{Overview of \modelname.}
    We use estimated depth to place source latents in a sparse voxel memory.
    For each target view, a single visibility query identifies the voxels
    used for both latent reading and keyframe retrieval. Cross-attention
    uses the target camera rays and pose to fuse multi-view latents from
    the visible voxels. The same voxels vote for their associated source
    frames, and the selected keyframes provide reference latents in their
    original spatial layout. Both outputs condition the video DiT.
    During writeback, we place the generated latents in memory using
    estimated depth and compress redundant observations in local 3D
    regions by sharing latent codes.}
    \label{fig:framework}
\end{figure*}

Our contributions are summarized as follows:
\begin{itemize}
    \item We propose VILM, a voxel-indexed latent memory that stores representations of the same scene surface from multiple viewpoints. A target-conditioned reader fuses these observations into spatially aligned features for video generation.
    \item We compress redundant representations to limit memory growth while preserving complementary features across viewpoints. We reuse visibility information and source frame indices from memory readout to retrieve keyframe latents, reducing the cost of retrieval and conditioning by avoiding additional rendering and VAE encoding.
    \item We demonstrate competitive forward generation quality,
    improved viewpoint revisiting, and reduced inference and
    memory overhead on RealEstate10K and DL3DV.

\end{itemize}
\section{Related Work}
\subsection{Video diffusion models}

Diffusion and flow-matching models have advanced video synthesis by combining
visual generation with temporal modeling. Early methods incorporated temporal
attention or 3D convolutions into image-generation
architectures~\cite{ho2022videodiffusion,blattmann2023align, Wu_2023_ICCV,guo2023animatediff}, while later systems
improved quality through large-scale video training~\cite{yang2025cogvideox,wan2025,Wang2025}.
Many video generators operate in a compressed VAE latent space to reduce
computational costs~\cite{Chen_2024_CVPR}. Autoregressive and streaming approaches extend video generation beyond
fixed-length clips by conditioning newly generated frames or segments
on earlier outputs~\cite{chen2025diffusion,yin2025causvid,
huang2025selfforcing,yesiltepe2026infinityrope,
ICLR2026_935151cc,ICLR2026_91a1610c,Cui_2026_CVPR,ICLR2026_8a30aba6}. Despite these advances, temporal coherence alone does not ensure
consistent scene geometry across viewpoints~\cite{wu2025videoworldmodels}.
Our work complements pretrained video generators with spatially organized
latent memory, providing historical information for generation under camera
motion.

\subsection{Camera-controllable video generation}
Camera-controllable video generation aims to synthesize videos that follow specified camera trajectories. Existing methods incorporate camera parameters through dedicated control modules or attention mechanisms~\cite{he2025cameractrl,zheng2024cami2v,bahmani2025vd3d}, enabling explicit control over viewpoint changes. Other approaches project source observations into target views using depth-based warping or render an explicit 3D representation to guide generation~\cite{feng2025i2vcontrolcamera,yu2025viewcrafter,ren2025gen3c,Zhang_2025_CVPR,Lin_2026_CVPR}. These strategies improve camera controllability and geometric alignment, but following a camera trajectory does not by itself ensure that scene content remains consistent across generated views. When the camera revisits a region, earlier observations provide a reference for the scene’s geometry and appearance~\cite{xiao2025worldmem,wu2025videoworldmodels,Zhang_2026_CVPR}. This motivates using scene memory alongside camera control.

\subsection{Memory representations and retrieval}

RGB-space memories store scene appearance in colored 3D
representations or historical RGB frames. ViewCrafter~\cite{yu2025viewcrafter}
and GEN3C~\cite{ren2025gen3c} render colored point clouds along the
target camera trajectory to guide generation. Voyager~\cite{Huang_2025}
renders RGB and depth from a point-cloud cache that grows as new
frames are generated. Spatia~\cite{Zhao_2026_CVPR} also updates a
scene point cloud during generation, while FlexWorld~\cite{NEURIPS2025_fb23e1cb}
progressively expands a 3D Gaussian representation.
SPMem~\cite{wu2025videoworldmodels} complements rendered views with
historical reference frames, and VMem~\cite{Li_2025_ICCV} retrieves
past views by indexing the surfaces they observe.

Latent-space memories store scene features in the representation
used by the video diffusion model. LSM-World~\cite{wang2026latentspatialmemory}
projects 3D points with latent features and reads the frontmost
feature at each target cell. Robust Dreamer~\cite{chen2026robustdreamer}
reads features through Gaussian splatting. Different views of the
same surface can capture different details. For example, a frontal
view of a wall can reveal fine textures that are harder to see at a
grazing angle. \modelname{} therefore retains multiple observations
per voxel and uses target-conditioned attention to fuse them for
the requested view. For keyframe retrieval, \modelname{} reuses
the visible voxels and their associated source-frame indices to
select references. It reads the selected latent grids directly
from memory in their original spatial layout.
\section{Method}

As illustrated in Fig.~\ref{fig:framework}, \modelname organizes historical latent observations from multiple viewpoints in a voxel-indexed 3D memory. Given a target camera trajectory, it identifies visible voxels and aggregates their stored observations through target-conditioned cross-attention. We select keyframes by voting over the source frames associated with visible voxels. The selected keyframes provide unwarped reference latents. Together, these conditions guide the generator to synthesize the next video segment. We use estimated depth to place the newly generated latents in 3D and write them back to memory. During writeback, we compress the memory by sharing a latent code among nearby observations with similar geometry, viewing conditions, and latent features.

\subsection{Preliminaries}

Given an initial image \(I_0\) and a camera trajectory \(\{(K_t,T_t)\}_t\),
a conditional video generator synthesizes a video along the specified
trajectory. Here, \(K_t\) denotes the camera intrinsics and \(T_t\) the
camera-to-world transformation at frame \(t\). A frozen video VAE encodes
a video clip \(I\) into a spatiotemporally compressed latent tensor
\(Z=E(I)\). Its decoder reconstructs the clip as \(\hat{I}=D(Z)\).
The video generator operates in this latent space, conditioned on
camera information and visual context.

The model generates the video autoregressively in segments. Each
subsequent segment is conditioned on recent frames. The generated
latents are decoded into video frames, and the process repeats along
the camera trajectory. To reuse observations beyond the recent context,
\modelname{} stores historical latents in a spatial memory and retrieves
them to condition subsequent segments.

\subsection{Voxel-indexed latent memory}
\label{sec:latent_memory}

\modelname groups historical latent observations by their 3D positions. Each occupied voxel can contain observations from multiple viewpoints, which the model can retrieve and fuse for target-view generation.

\paragraph{Memory organization.}
Let \(\mathcal V\) be the set of occupied voxel indices. We express the
memory as \(\mathcal M=\{\mathcal M_{\mathbf v}\}_{\mathbf v\in\mathcal V}\),
where \(\mathcal M_{\mathbf v}\) groups the observations assigned to
voxel \(\mathbf v\):
\begin{equation}
    \mathcal M_{\mathbf v}
    =
    \left\{
        (\mathbf x_i,\mathbf d_i,\mathbf z_i,s_i,\mathbf u_i)
    \right\}_{i=1}^{N_{\mathbf v}},
\end{equation}
where \(N_{\mathbf v}\) is the number of observations in voxel
\(\mathbf v\). Each observation records its 3D position \(\mathbf x_i\),
source viewing direction \(\mathbf d_i\), and latent feature
\(\mathbf z_i=\mathcal G_{s_i}(\mathbf u_i)\). Here, \(s_i\) identifies
the source frame and \(\mathbf u_i\) locates the feature in its latent
grid \(\mathcal G_{s_i}\). The source frame index links each observation
to a candidate for keyframe retrieval.

\paragraph{Memory update.}
The initial image and subsequently generated frames provide observations for memory construction and update. We estimate their depth maps using the pretrained DA3~\cite{lin2511depth} depth estimator and use the corresponding camera parameters to back-project valid latent-grid locations into world coordinates. We assign each observation to a voxel based on its resulting 3D position and add it to the memory. For generated frames, we use the latents produced by the generator and estimate depth from the decoded images.

\begin{figure}[t]
    \centering
    \includegraphics[width=\linewidth]{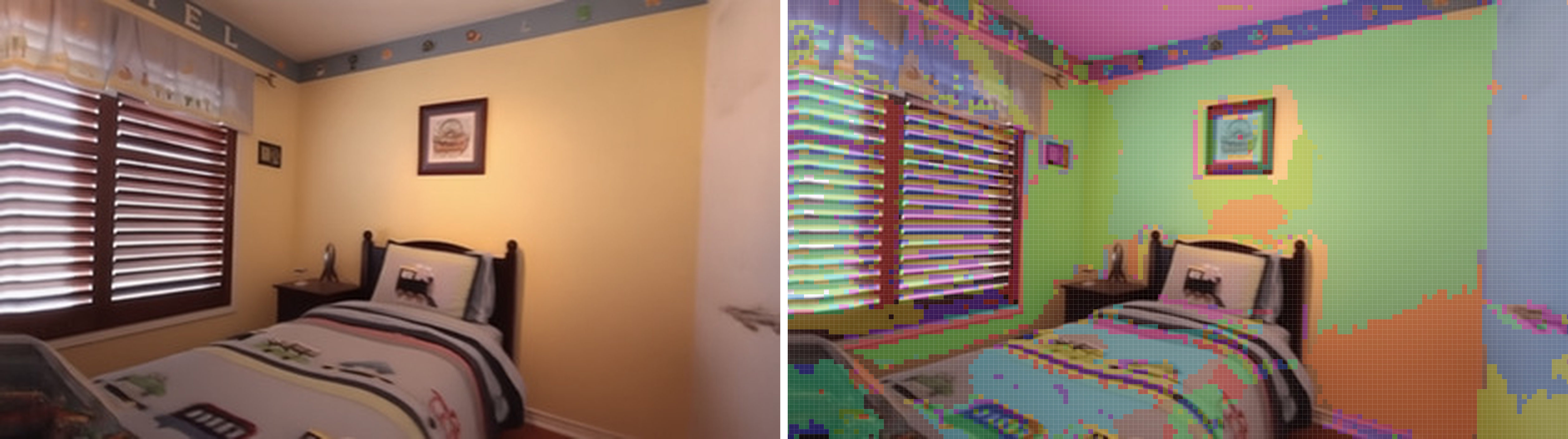}
    \caption{\textbf{Latent sharing with our memory compression method.}
    The left panel shows the original input frame. The right panel
    overlays the result of our compression method on the same frame,
    using the same color for locations that share a representative latent.}
    \label{fig:memory_compression}
\end{figure}

\paragraph{Memory compression.}
Nearby observations of the same surface often contain redundant latent
features. To reduce storage, we allow nearby locations to share a
representative latent vector. We compare features within the same local
3D region and check their viewing directions and surface geometry.
These checks reduce the risk of merging features from different surfaces
or from substantially different views of the same surface. If the
features are also sufficiently similar, we store one of the original
vectors and let both locations reference it. Features that do not meet
these conditions are stored separately. Figure~\ref{fig:memory_compression}
illustrates how multiple locations can share a representative latent.

During compression, we estimate local surface normals from neighboring 3D points back-projected from the source depth maps. For each pair of latent features, we check whether the surface normals
at their 3D locations are nearly parallel. We also measure the distance
from each location to the tangent plane at the other. The distance
check helps distinguish nearby surfaces with similar orientations.
Among the candidates that pass the geometric and viewing checks, we
reuse the first stored vector whose latent difference falls within a
threshold. We describe the full procedure for merging latent features
in the supplementary material.

\begin{table*}[t]
\centering
\small
\setlength{\tabcolsep}{3.5pt}
\caption{\textbf{Forward video generation on RealEstate10K and DL3DV.}
We evaluate 64 target frames per scene.
The best and second-best results for each metric are highlighted
in bold and underlined, respectively.}
\label{tab:forward}
\begin{tabular}{@{}lccccc@{\hspace{1.25em}}ccccc@{}}
\toprule
& \multicolumn{5}{c}{RealEstate10K} & \multicolumn{5}{c}{DL3DV} \\
\cmidrule(lr){2-6}\cmidrule(lr){7-11}
Method & PSNR$\uparrow$ & SSIM$\uparrow$ & LPIPS$\downarrow$
       & DINOv2$_{\mathrm{sim}}\uparrow$ & CLIP$_{\mathrm{sim}}\uparrow$
       & PSNR$\uparrow$ & SSIM$\uparrow$ & LPIPS$\downarrow$
       & DINOv2$_{\mathrm{sim}}\uparrow$ & CLIP$_{\mathrm{sim}}\uparrow$ \\
\midrule
\multicolumn{11}{@{}l}{\textit{Camera conditioning}} \\
CameraCtrl & 13.09 & 0.3568 & 0.4653 & 0.6613 & 0.8126
               & 10.13 & 0.2266 & 0.5847 & 0.3805 & 0.7017 \\
MotionCtrl & 12.14 & 0.3207 & 0.5329 & 0.6383 & 0.8121
               & 9.99 & 0.1815 & 0.5892 & 0.5705 & 0.7849 \\
\midrule
\multicolumn{11}{@{}l}{\textit{RGB-space memory}} \\
GEN3C & \underline{17.46} & \textbf{0.5394} & \textbf{0.2847} & \underline{0.8804} & \textbf{0.9126}
      & 14.66 & \underline{0.4132} & 0.3749 & 0.7303 & 0.8335 \\
ViewCrafter & 15.47 & 0.4735 & 0.3479 & 0.8249 & 0.8999
            & \underline{14.68} & 0.4001 & 0.3856 & 0.7148 & 0.8505 \\
Voyager & 15.74 & 0.4600 & 0.3569 & 0.7892 & 0.8968
        & 13.08 & 0.3460 & 0.4335 & 0.6568 & 0.7910 \\
VMem & 16.02 & 0.4652 & 0.3608 & 0.8181 & 0.8750
     & 13.32 & 0.3506 & 0.4417 & 0.7211 & 0.8465 \\
FlexWorld & 16.23 & 0.4822 & 0.3057 & 0.8564 & 0.9023
          & 13.77 & 0.3569 & \textbf{0.3602} & \underline{0.7455} & \textbf{0.8634} \\
\midrule
\multicolumn{11}{@{}l}{\textit{Latent-space memory}} \\
Robust Dreamer & 16.95 & 0.5047 & 0.3548 & 0.7902 & 0.8706
               & 12.64 & 0.2727 & 0.5770 & 0.6166 & 0.7933 \\
LSM-World & 15.93 & 0.4469 & 0.3824 & 0.8363 & 0.9005
          & 12.99 & 0.3357 & 0.4672 & 0.6933 & 0.8420 \\
\modelname{} (Ours) & \textbf{17.65} & \underline{0.5295} & \underline{0.2934} & \textbf{0.8924} & \underline{0.9028}
                   & \textbf{15.23} & \textbf{0.4239} & \underline{0.3648} & \textbf{0.7576} & \underline{0.8563} \\
\bottomrule
\end{tabular}
\end{table*}

\subsection{Latent Readout and Keyframe Retrieval}
\label{sec:memory_access}

Given the target camera trajectory, \modelname queries its memory to
construct latent conditions for generation and retrieve historical
reference frames. Both operations use the same visibility query to
identify which memory units are visible in each target view.

\paragraph{Visibility query.}
For each target camera, we project the 3D positions of memory units onto
the target latent grid. We discard projections behind the camera or
outside the grid. If multiple units project to the same grid cell, we
keep the unit with the smallest depth in that view. We then collect the
historical observations stored in each visible unit. The reader fuses
their latent features, and their source indices identify candidate
reference frames.

\paragraph{Target-view latent reading.}
For each visible memory unit, we use cross-attention to fuse latent
features from different source viewpoints. The target viewing direction
provides the query input, and the stored source directions and latent
features provide the inputs to the key and value projections. For voxel
\(\mathbf v\) in target view \(t\), the reader computes
\begin{equation}
    \widehat{\mathbf z}_{t,\mathbf v}
    =
    \operatorname{CrossAttn}\left(
        \mathbf d_{t,\mathbf v},\,
        \{(\mathbf d_i,\mathbf z_i)\}_{i=1}^{N_{\mathbf v}}
    \right),
\end{equation}
where \(\mathbf d_{t,\mathbf v}\) is the target viewing direction at
voxel \(\mathbf v\), and \((\mathbf d_i,\mathbf z_i)\) is the viewing
direction and latent feature of its \(i\)-th source observation. We place
the resulting feature at the voxel's projected location on the target
latent grid. The resulting grid conditions video generation.

\paragraph{Historical keyframe retrieval.}
We retrieve historical keyframes by voting over the source frames
associated with visible memory units. Each visible unit casts one vote
per distinct source frame in each target view. Let \(\mathcal U\) contain
the pairs \((t,\mathbf v)\) in the target segment that are visible and
not yet covered by a selected reference. We score each source frame \(s\)
by the number of remaining pairs it covers:
\begin{equation}
    \operatorname{score}(s)
    =
    \left|
    \left\{
        (t,\mathbf v)\in\mathcal U
        \mid s\in\mathcal S_{\mathbf v}
    \right\}
    \right|,
\end{equation}
where \(\mathcal S_{\mathbf v}\) is the set of distinct source indices
stored in voxel \(\mathbf v\).

At each round, we select the source frame with the highest score and
remove the pairs it covers from \(\mathcal U\). We then recompute the
scores so that the next reference is selected based on the content it
adds. Selection stops once we have chosen \(B\) references or no remaining
source frame adds coverage. The generator receives the selected source
latent grids in their original layout alongside the latent grid produced
by the reader.


\subsection{Conditioning and training}
\label{sec:conditioning_training}

\paragraph{Conditioning the video generator.}
\modelname{} conditions the video generator on the memory readout and
the retrieved keyframe latents. The memory readout passes through a
ControlNet-style branch that adds residual features to multiple layers
of the diffusion transformer. The retrieved keyframe latents are
concatenated with the video latents along the temporal dimension.
This preserves the keyframes' original spatial layout and allows the
video tokens to attend to the keyframe tokens through self-attention.

\paragraph{Training procedure.}
We train the latent reader, the conditioning branch, and the LoRA
modules in sequence. For reader training, we construct the memory
from historical observations and use a held-out clip for supervision.
The frozen video VAE encodes the historical and target clips using
the same protocol. For each target view \(t\), the reader predicts a
latent grid \(\widehat Z_t\). We minimize the reconstruction loss
over target grid cells with valid memory support,
\begin{equation}
    \mathcal L_{\mathrm{read}}
    =
    \frac{1}{|\Omega|}
    \sum_{(t,\mathbf u)\in\Omega}
    \left\|
        \widehat Z_t(\mathbf u)-Z_t^\star(\mathbf u)
    \right\|_2^2,
\end{equation}
where \(Z_t^\star\) is the target latent grid encoded by the frozen VAE
and \(\Omega\) is the set of supported target grid cells across the
clip. The target clip is excluded from memory construction.

After training the reader, we freeze it and train the conditioning
branch with the pretrained backbone frozen. We then freeze the
conditioning branch and update only the LoRA modules in the backbone.
Both stages use the backbone's flow-matching objective on the target
video latents.
\section{Experiments}
\begin{figure*}[t]
    \centering
    \includegraphics[width=\textwidth]{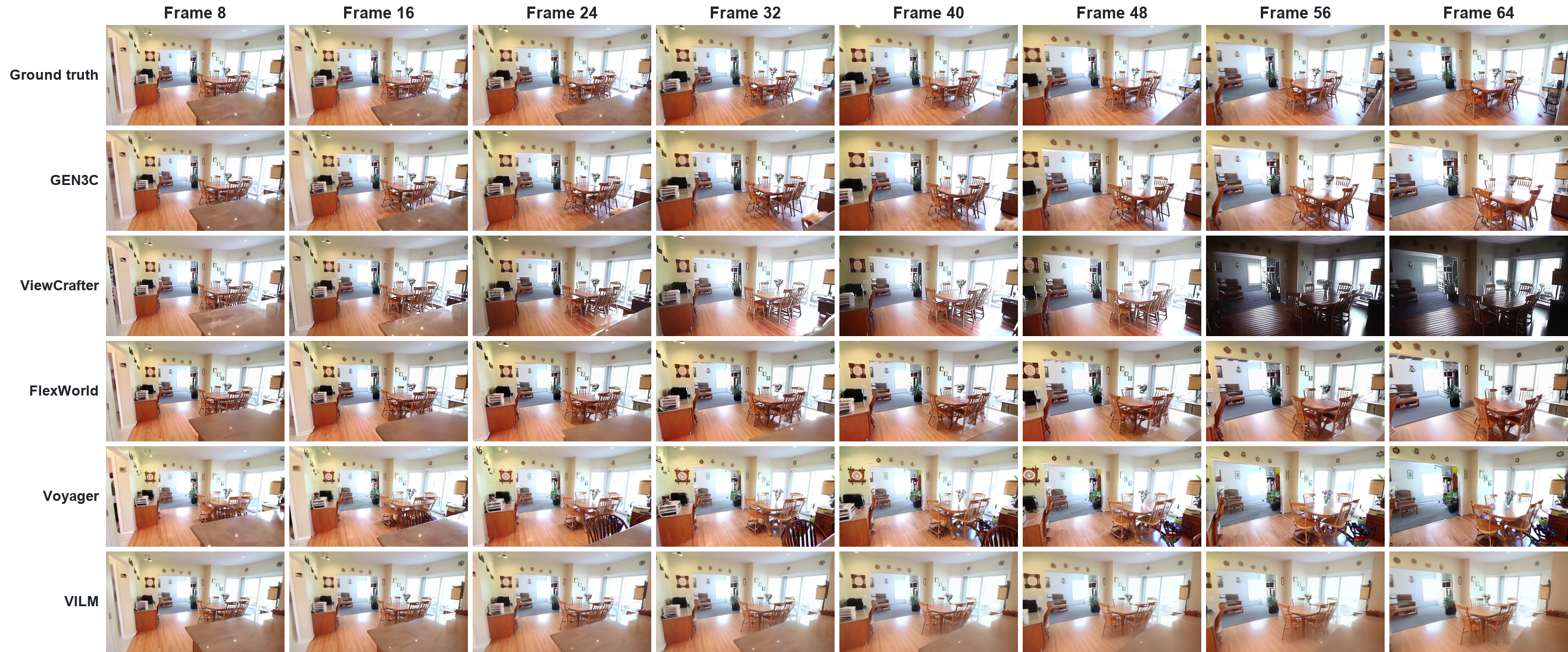}
    \caption{\textbf{Qualitative comparison of forward video generation
    on RealEstate10K.} We show ground-truth and generated frames at
    eight target camera poses along the same trajectory.
    As the camera approaches the dining area, the size and position
    of the table in \modelname{}'s outputs remain closer to the
    ground truth, particularly in the later frames.}
    \label{fig:forward_qual}
\end{figure*}

\subsection{Experimental setup}

\paragraph{Implementation details.}
We use Wan2.2-TI2V-5B~\cite{wan2025} as the video generation backbone and freeze its
pretrained weights and video VAE. We inject the memory readout through
a VACE conditioning branch~\cite{Jiang_2025_ICCV}, which adds residuals
to every other transformer block. We concatenate the retrieved keyframe
latents with the video latents along the temporal dimension.

We train on 16 NVIDIA H20 GPUs with a global batch size of 16.
We set both the LoRA rank and \(\alpha\) to 64. We apply the adapters
to the query, key, value, and output projections of the attention layers
and to both linear layers of each feed-forward network.
We use AdamW to train the VACE branch for 10,000 steps at a learning
rate of \(10^{-4}\), then train the LoRA adapters for 10,000 steps at
a learning rate of \(10^{-5}\).

\paragraph{Datasets.}
We train \modelname{} on over 40,000 video clips drawn from
RealEstate10K~\cite{zhou2018stereo} and DL3DV~\cite{Ling_2024_CVPR}.
RealEstate10K provides camera intrinsics and poses for its video clips,
and DL3DV covers a range of indoor and outdoor scenes. We evaluate
generation quality on 100 clips from each dataset. 
Training and evaluation clips are sampled from disjoint scenes.

\paragraph{Baselines and metrics.}
We compare with GEN3C~\cite{ren2025gen3c}, ViewCrafter~\cite{yu2025viewcrafter},
Voyager~\cite{Huang_2025}, FlexWorld~\cite{NEURIPS2025_fb23e1cb},
VMem~\cite{Li_2025_ICCV}, LSM-World~\cite{wang2026latentspatialmemory},
Robust Dreamer~\cite{chen2026robustdreamer}, CameraCtrl~\cite{he2025cameractrl},
and MotionCtrl~\cite{wang2024motionctrl}. Since trained checkpoints for
LSM-World and Robust Dreamer are unavailable, we adapt the released
LSM-World implementation and reproduce Robust Dreamer, using the same Wan2.2-TI2V-5B backbone as \modelname{}
for both. The remaining baselines use their original backbones
and generation windows so that each method is evaluated in the
configuration it was designed for.

We score RGB PSNR, SSIM~\cite{Zhou_Wang_2004},
LPIPS~\cite{Zhang_2018_CVPR}, DINOv2 similarity~\cite{oquab2024dinov2},
and CLIP similarity~\cite{radford2021clip} on frames aligned to
$512\times288$ and matched by camera timestamp. We compute PSNR and SSIM
on RGB images and use the AlexNet variant of LPIPS. For DINOv2 and CLIP,
we compute the cosine similarity between the image embeddings of each
generated frame and its corresponding ground-truth frame, using DINOv2
ViT-B/14 and CLIP ViT-L/14, respectively, with each encoder's default
preprocessing. For each scene, we average the scores over the evaluated
frames after the initial conditioning image, then average the scene
scores with equal weight.

\begin{table*}[t]
\centering
\small
\setlength{\tabcolsep}{3.5pt}
\caption{\textbf{Revisit accuracy on RealEstate10K and DL3DV.}
We evaluate 64 return frames per scene against ground-truth
images at the corresponding camera poses.
The best and second-best results for each metric are highlighted
in bold and underlined, respectively.}
\label{tab:loop_accuracy}
\begin{tabular}{@{}lccccc@{\hspace{1.25em}}ccccc@{}}
\toprule
& \multicolumn{5}{c}{RealEstate10K} & \multicolumn{5}{c}{DL3DV} \\
\cmidrule(lr){2-6}\cmidrule(lr){7-11}
Method & PSNR$\uparrow$ & SSIM$\uparrow$ & LPIPS$\downarrow$
       & DINOv2$_{\mathrm{sim}}\uparrow$ & CLIP$_{\mathrm{sim}}\uparrow$
       & PSNR$\uparrow$ & SSIM$\uparrow$ & LPIPS$\downarrow$
       & DINOv2$_{\mathrm{sim}}\uparrow$ & CLIP$_{\mathrm{sim}}\uparrow$ \\
\midrule
\multicolumn{11}{@{}l}{\textit{Camera conditioning}} \\
CameraCtrl & 10.37 & 0.1743 & 0.6576 & 0.2264 & 0.6354
               & 6.59 & 0.1036 & 0.8022 & 0.0862 & 0.5740 \\
MotionCtrl & 8.77 & 0.2410 & 0.7183 & 0.1525 & 0.6174
               & 7.62 & 0.1735 & 0.7361 & 0.1845 & 0.5983 \\
\midrule
\multicolumn{11}{@{}l}{\textit{RGB-space memory}} \\
GEN3C & \underline{16.34} & \underline{0.4982} & \underline{0.3159} & \textbf{0.8865} & \underline{0.8878}
      & \underline{14.27} & \underline{0.3936} & \underline{0.3860} & \underline{0.7215} & \underline{0.8291} \\
ViewCrafter & 14.33 & 0.4287 & 0.4049 & 0.7401 & 0.8541
            & 13.52 & 0.3297 & 0.4612 & 0.5718 & 0.7624 \\
Voyager & 15.43 & 0.4586 & 0.3602 & 0.7919 & 0.8744
        & 12.21 & 0.3353 & 0.4546 & 0.6529 & 0.7873 \\
VMem & 15.21 & 0.4407 & 0.3817 & 0.6932 & 0.8156
     & 12.97 & 0.3576 & 0.4450 & 0.6750 & 0.8243 \\
FlexWorld & 15.39 & 0.4620 & 0.3378 & 0.8268 & 0.8802
          & 13.49 & 0.3509 & 0.4129 & 0.6775 & 0.8208 \\
\midrule
\multicolumn{11}{@{}l}{\textit{Latent-space memory}} \\
Robust Dreamer & 16.19 & 0.4828 & 0.3548 & 0.5722 & 0.7593
               & 13.64 & 0.3727 & 0.4570 & 0.6609 & 0.6922 \\
LSM-World & 15.06 & 0.4276 & 0.4062 & 0.7453 & 0.8360
          & 13.30 & 0.3447 & 0.4428 & 0.6823 & 0.7738 \\
\modelname{} (Ours) & \textbf{16.93} & \textbf{0.5116} & \textbf{0.3065} & \underline{0.8743} & \textbf{0.8914}
                   & \textbf{14.59} & \textbf{0.4021} & \textbf{0.3806} & \textbf{0.7715} & \textbf{0.8499} \\
\bottomrule
\end{tabular}
\end{table*}

\begin{figure*}[t]
    \centering
    \includegraphics[width=.85\textwidth]{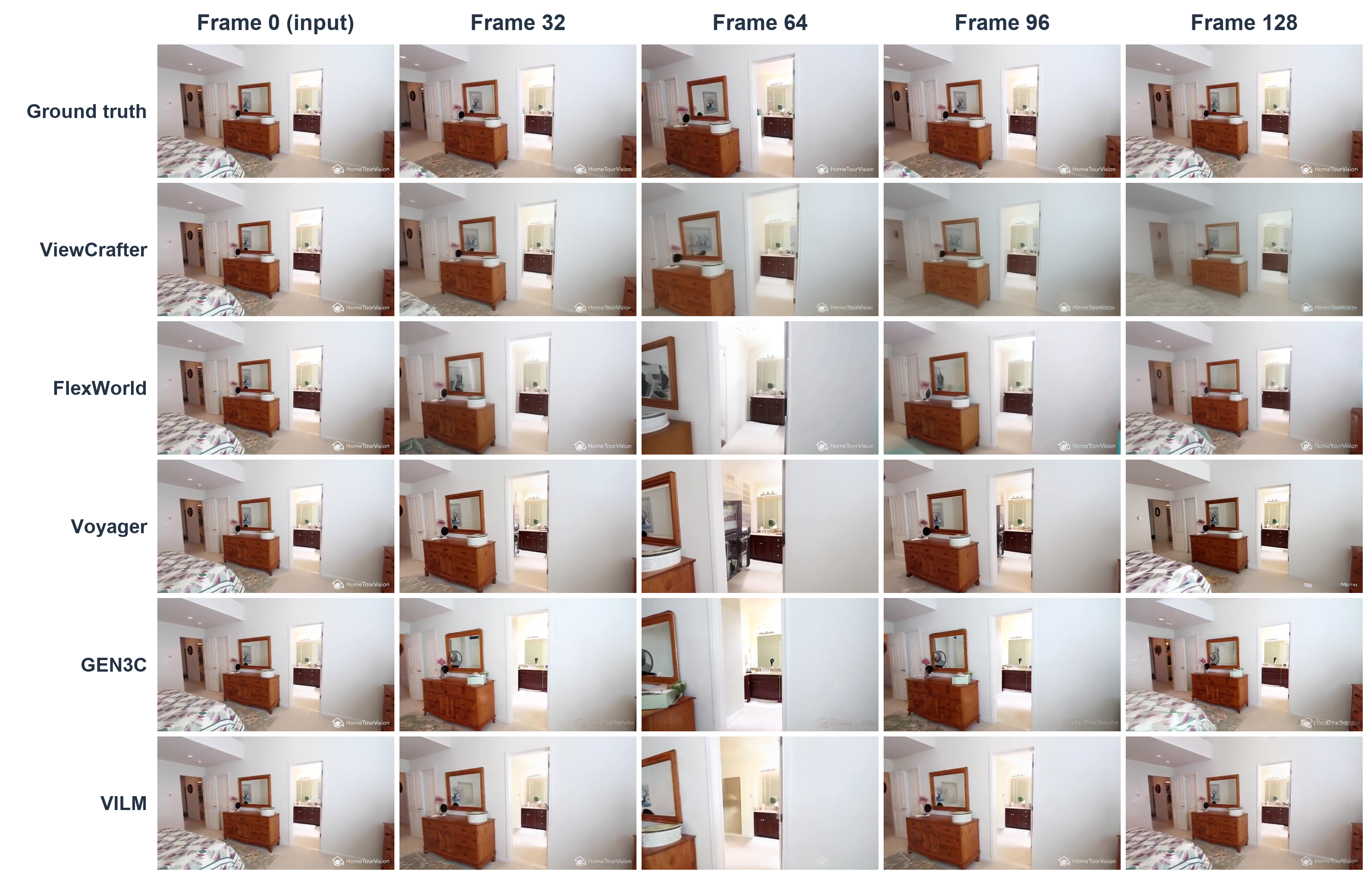}
   
    \caption{\textbf{Qualitative results for viewpoint revisiting on RealEstate10K.}
    We show ground-truth and generated views at selected camera poses
    along the forward and return trajectories. When the camera returns
    to the initial viewpoint at frame 128, VILM better recovers the
    bedspread texture in the lower-left corner compared with other methods.}

    \label{fig:revisit_staircase}
\end{figure*}

\subsection{Forward Video Generation}
We evaluate forward video generation on RealEstate10K and DL3DV.
Each method receives the same initial RGB image and the camera poses
for the full trajectory. We score the first 64 frames after the
initial image against the ground-truth frames at the corresponding
camera poses.

As shown in Table~\ref{tab:forward}, \modelname achieves the highest
PSNR on both datasets, with 17.65~dB on RealEstate10K and 15.23~dB on
DL3DV. It also achieves the highest DINOv2 similarity on both datasets,
ranks second in SSIM, LPIPS, and CLIP similarity on RealEstate10K,
and achieves the highest SSIM while ranking second in LPIPS and
CLIP similarity on DL3DV. These results show that \modelname
is competitive for forward video generation.

As shown in Fig.~\ref{fig:forward_qual}, \modelname preserves the
spatial arrangement of the dining area across the generated views
and maintains the overall brightness of the ground truth as the
camera moves through the room.

\begin{table}[h]
\caption{\textbf{Ablation of latent readout and keyframe retrieval
on RealEstate10K.} We evaluate single-view and multi-view readout
with FOV retrieval and visibility voting.}
\label{tab:ablation}
\centering
\small
\setlength{\tabcolsep}{3pt}
\begin{tabular}{@{}llccc@{}}
\toprule
Readout & Retrieval & PSNR$\uparrow$ & SSIM$\uparrow$ & LPIPS$\downarrow$ \\
\midrule
Single-view & FOV & 15.47 & 0.4765 & 0.3621 \\
Single-view & Visibility voting & 15.86 & 0.4905 & 0.3424 \\
Multi-view  & FOV & 16.35 & 0.5059 & 0.3201 \\
Multi-view  & Visibility voting & \textbf{16.93} & \textbf{0.5116} & \textbf{0.3065} \\
\bottomrule
\end{tabular}
\end{table}

\subsection{Viewpoint Revisiting}
We evaluate viewpoint revisiting on RealEstate10K and DL3DV. Each
method receives the same initial RGB image and the camera poses for
a round trip. After 64 forward frames, the camera retraces the
trajectory in reverse and reaches the input viewpoint at frame 128.
We compare the 64 return frames with ground-truth images at the
corresponding camera poses.

As shown in Table~\ref{tab:loop_accuracy}, \modelname achieves the
highest PSNR on both datasets, with 16.93~dB on RealEstate10K and
14.59~dB on DL3DV. It also achieves the best SSIM, LPIPS, and CLIP
similarity on both datasets, while ranking first in DINOv2 similarity
on DL3DV and second on RealEstate10K. Relative to the baselines,
\modelname shows a stronger advantage in viewpoint revisiting than
in forward generation, suggesting that its latent memory helps
reconstruct previously observed scene content more faithfully
when the camera returns.

Figure~\ref{fig:revisit_staircase} illustrates how the methods recover
previously observed views. The return views generated by \modelname
largely preserve the scene layout and appearance of the ground truth.

\subsection{Ablation study}
We ablate two choices in the memory readout on the
RealEstate10K viewpoint revisiting benchmark. For latent readout, we compare
reading a single source observation per query with fusing observations
from multiple source views. For keyframe retrieval, we compare
FOV-based retrieval with our visibility voting strategy.
Table~\ref{tab:ablation} reports all four combinations under a shared
protocol that fixes the camera trajectories, checkpoints for shared
components and evaluation
procedure.

\noindent\textbf{Multi-view reading.}
Table~\ref{tab:ablation} shows that multi-view reading improves all
three metrics under both retrieval strategies. With FOV retrieval
held fixed, it raises PSNR by 0.88~dB and SSIM by 0.0294 and lowers
LPIPS by 0.0420. These gains show the benefit of combining observations
from multiple source views.

\noindent\textbf{Keyframe retrieval.}
Visibility voting improves all three metrics with both single-view
and multi-view readout. With multi-view readout, switching from FOV
retrieval to visibility voting raises PSNR by 0.58~dB and SSIM by
0.0057 and lowers LPIPS by 0.0136. The gains under both readout
settings show that selecting keyframes based on scene content visible
from the target view improves generation quality.

We further evaluate the effect of our memory compression
mechanism on generation quality and storage overhead
in the supplementary material.

\subsection{Computational Efficiency}
We measure end-to-end inference time per generated frame and
the peak scene-memory size on a single NVIDIA H20. Each method
generates 160 frames per trajectory. We select three representative
memory-based methods for comparison: VMem retrieves historical
RGB observations, GEN3C renders conditioning images from
RGB-space memory, and LSM-World directly accesses latent-space
memory. These methods represent distinct memory access strategies,
providing a comparison of inference and storage efficiency.

\begin{table}[t]
\caption{\textbf{Inference efficiency on an NVIDIA H20.}
All methods generate 160 frames per trajectory.
Peak scene-memory size measures the storage occupied by
cached scene observations, excluding model parameters
and intermediate activations.}
\label{tab:efficiency}
\centering
\small
\begin{tabular}{@{}lcc@{}}
\toprule
Method & \shortstack{Time$\downarrow$\\(s/frame)}
       & \shortstack{Peak Scene-Memory$\downarrow$\\(MiB)} \\
\midrule
VMem       & 11.56          & 271.7 \\
LSM-World  & 1.288          & 28.41 \\
GEN3C      & 9.452          & 125.6 \\
\modelname & \textbf{1.071} & \textbf{16.95} \\
\bottomrule
\end{tabular}
\end{table}

As shown in Table~\ref{tab:efficiency}, \modelname achieves the
lowest inference time and scene-memory footprint. Compared with
the RGB-space memory methods VMem and GEN3C, it achieves
10.8$\times$ and 8.83$\times$ faster inference while reducing
memory storage by 93.8\% and 86.5\%, respectively.
Compared with the latent-space baseline LSM-World, \modelname
further reduces inference time by 16.8\% and memory storage
by 40.3\%. These results highlight the efficiency of our
latent-space memory design, which combines direct latent
access with memory compression to reduce computational
and storage overhead. 
We further compare how memory usage evolves with the number
of generated frames in the supplementary material.


\section{Conclusion}
We presented \modelname{}, a voxel-indexed latent memory for
camera-controlled video generation. A target-conditioned reader fuses
latent observations from multiple viewpoints, while the same visibility
query identifies historical keyframes through source-frame voting.
During writeback, nearby observations can share a representative latent
vector, reducing the storage needed as scene history accumulates.
Experiments on RealEstate10K and DL3DV show that \modelname{} is
competitive in forward generation and improves viewpoint revisiting. It also achieves a smaller peak scene-memory footprint
than LSM-World under the same Wan2.2 backbone.

Our experiments assess spatial consistency over a limited generation
horizon. It remains unclear how well the memory preserves scene layout
and appearance over much longer videos, especially when the camera
returns to a region after exploring many new viewpoints. Over these
longer trajectories, errors in estimated geometry or generated
appearance can accumulate as new observations are written back.
Future work will investigate how to identify reliable observations,
use revisits to correct accumulated drift, and retain details that may
be needed much later while keeping memory growth manageable.
\clearpage
\bibliographystyle{ieeenat_fullname}
\bibliography{references}
\clearpage
\onecolumn
\pagestyle{empty}
\pdfbookmark[1]{Supplementary Material}{supplement}
\newcommand{\supppage}[1]{%
  \thispagestyle{empty}%
  \AddToHookNext{shipout/background}{\put(0,-\paperheight){\includegraphics[page=#1,width=\paperwidth]{supplementary.pdf}}}%
  \null\clearpage}
\supppage{1}\supppage{2}\supppage{3}\supppage{4}
\supppage{5}\supppage{6}\supppage{7}\supppage{8}
\end{document}